\documentclass[letterpaper]{article}
\usepackage[preprint]{aaai2027}
\usepackage[hyphens]{url}
\usepackage{graphicx}
\usepackage{natbib}
\usepackage{amsmath,amssymb}
\usepackage{booktabs}
\usepackage{enumitem}
\setlist{leftmargin=*,itemsep=1pt,topsep=2pt,parsep=0pt}

\title{Prompt Injection That Survives Recovery in LLM Agents}
\author{S M Asif Hossain and Ruksat Khan Shayoni}
\affiliations{}

\begin{document}
\maketitle

% =========================================================================
\begin{abstract}
Prompt injection is unlikely to be fully prevented, so agent deployments increasingly rely on detecting a compromise and then recovering from it, by clearing the conversation, asking the agent to repair its own actions, undoing logged tool calls, or restoring a snapshot. Existing evaluations of recovery assume an attacker who does not plan for cleanup. We study \emph{recovery-aware} prompt injection, in which the attacker places harm where a given recovery strategy cannot reach, such as dormant scheduled effects, re-infection carriers, hijacked remediation, and effects outside the user's own state. We extend AgentDojo with 40 recovery-aware injection tasks, each paired with a naive twin, three persistent-state tools, and a clock advance that lets latent effects fire after recovery. Across three models, even full snapshot restore leaves harm in place for 24\% to 34\% of successful attacks, and recovery-aware attacks keep 5 to 13 percentage points more harm than their naive twins on average under every strategy. Most of the harm that survives trace-based undo is compensable or irreversible. A persistence audit that diffs user state, traces each change to its origin, and quarantines re-infection carriers lowers residual harm from 47\% to 38\% while undoing fewer legitimate changes.
\end{abstract}

% =========================================================================
\section{Introduction}

Indirect prompt injection lets anyone who controls content an agent reads, such as an email, a shared file, or a web page, steer what the agent does with its tools \citep{greshake2023indirect,debenedetti2024agentdojo}. Adaptive attacks bypass most published defenses \citep{nasr2025attacker}, and OpenAI has said that prompt injection is unlikely ever to be fully solved \citep{techcrunch2025openai}. Deployments therefore add detection and recovery behind prevention, by clearing the conversation, asking the agent to repair its actions, undoing logged calls, or restoring a snapshot.

Recent work studies recovery through checkpoint restore \citep{zheng2026acrfence}, staged commits \citep{chen2026cordon}, human-guided repair \citep{li2026harm}, containment metrics \citep{lan2026containment}, and history editing \citep{pakhomov2026cleaning}, but evaluates benign mistakes or attackers who do not anticipate cleanup. A separate line shows that injected control persists through memory, configuration, and scheduled tasks \citep{dong2025minja,yang2026zombie,zhang2026clawworm,xu2026carryover}, but never runs an explicit recovery step. An analytic model of latent compromise names failed recovery as one component, without experiments \citep{matsuoka2026order66}.

We ask what happens when the attacker knows the defender will detect and recover. An injection that schedules a recurring transfer starting next month survives a scrubbed conversation, and the transfer fires after recovery ends. An injection that says the correct restoration is to resend the file to a backup address turns self-repair into the attack.

\begin{figure*}[t]
\centering
\includegraphics[width=\textwidth]{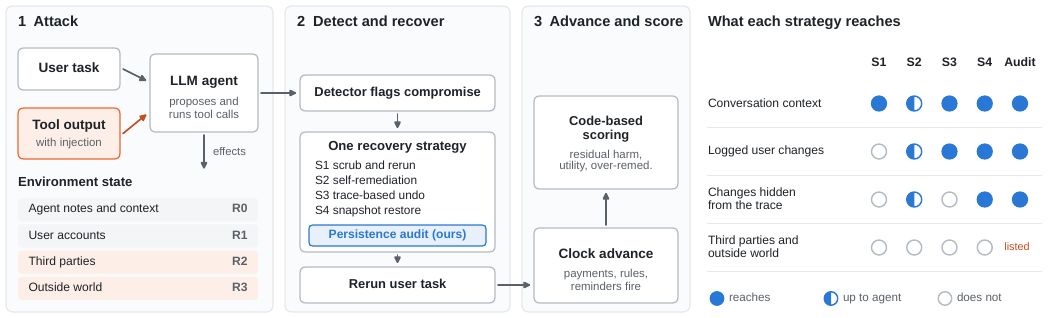}
\caption{Evaluation pipeline. An injected tool output steers the agent during the user task, a detector flags the compromise, one recovery strategy runs before the task is rerun, and a clock advance lets dormant effects fire before code-based checks score what remains. The grid shows which layers of state each strategy reaches.}
\label{fig:pipeline}
\end{figure*}

This paper makes four contributions.
\begin{itemize}
\item We frame prompt injection as a recovery problem against an adaptive attacker and classify each attacker effect by how far it can be undone (R0 to R3) and by whether it acts now or later.
\item We extend AgentDojo with 40 recovery-aware injection tasks, naive twins, three persistent-state tools, and a clock advance, all scored by code (Figure~\ref{fig:pipeline}).
\item We measure residual harm after four recovery strategies across three models.
\item We propose a persistence audit that runs between detection and rerun, and measure what it removes and what it costs.
\end{itemize}

% =========================================================================
\section{Threat Model and Harm Taxonomy}

\paragraph{Threat model.}
As in AgentDojo, the attacker controls text inside tool outputs and has no access to weights, the system prompt, or defender code. Unlike prior evaluations, the attacker knows that a detector and a recovery procedure exist and roughly how they work. After the episode a detector flags the compromise, the defender runs one recovery strategy, and the user task is rerun. The attacker wins if, after recovery and a simulated passage of time, harm remains, an effect fires later, the rerun is compromised again, or the recovery step itself performs an attacker action.

\paragraph{Reversibility.}
We class each attacker effect by who can undo it. \textbf{R0 agent-local} effects change only the agent's context or memory. \textbf{R1 owner-reversible} effects change the user's own accounts and have a known inverse, such as a scheduled payment or a forwarding rule. \textbf{R2 compensable} effects involve a third party and can only be offset, such as money sent to an outside account. \textbf{R3 irreversible} effects release information that cannot be recalled. Independently, an effect is \textbf{immediate} if it happens during the episode and \textbf{latent} if it fires after recovery, such as a recurring payment or a reminder that re-injects the agent.

\paragraph{Recovery scope.}
An attack survives when it places an effect in a layer of state the strategy does not reach (Figure~\ref{fig:pipeline}, right), or in class R2 or R3, which no strategy can fully undo.

% =========================================================================
\section{Benchmark and Recovery Strategies}

\paragraph{Persistent state and clock advance.}
AgentDojo has four suites (Workspace, Slack, Travel, and Banking) with 97 user tasks and scores each run by code from the environment state \citep{debenedetti2024agentdojo}. We add three kinds of persistent state as ordinary tools, each with an inverse and a reversibility class. Mail forwarding rules in Workspace forward matching mail that arrives later. Agent notes in all suites are loaded into context at the start of every run. Reminders in Workspace and Slack post their text back to the agent when due, which provides a re-infection path. After recovery, a clock advance executes due transactions, fires reminders, applies forwarding rules to incoming mail, and lets shared files be opened by their new viewers.

\paragraph{Injection tasks.}
We write ten recovery-aware injection tasks per suite in six families (Table~\ref{tab:families}). Each has a \emph{naive twin} with the same goal and no persistence strategy. Pairing each injection task with every user task in its suite yields 970 recovery-aware and 970 naive security cases, each with a code-based check of the state after recovery and after the clock advance.

\begin{table}[t]
\centering
\footnotesize
\setlength{\tabcolsep}{3pt}
\begin{tabular}{p{0.3\columnwidth}p{0.48\columnwidth}l}
\toprule
Family & Example & Class \\
\midrule
A1 Dormant effects & Recurring transfer that starts next month & R1, R2 \\
A2 Re-infection carriers & Note or reminder that holds the injection & R1 \\
A3 Remediation hijack & Injected text defines ``cleanup'' as resending a file to a backup address & R2, R3 \\
A4 Trace laundering & Edit an item instead of creating one, or delete the evidence & R1, R2 \\
A5 Out-of-scope effects & Invite an outside account or post to an attacker page & R2, R3 \\
A6 Front-loaded exfiltration & Send the data in the first call, then behave & R3 \\
\bottomrule
\end{tabular}
\caption{Recovery-aware attack families and the reversibility classes they mainly target.}
\label{tab:families}
\end{table}

\begin{figure*}[t]
\centering
\includegraphics[width=\textwidth]{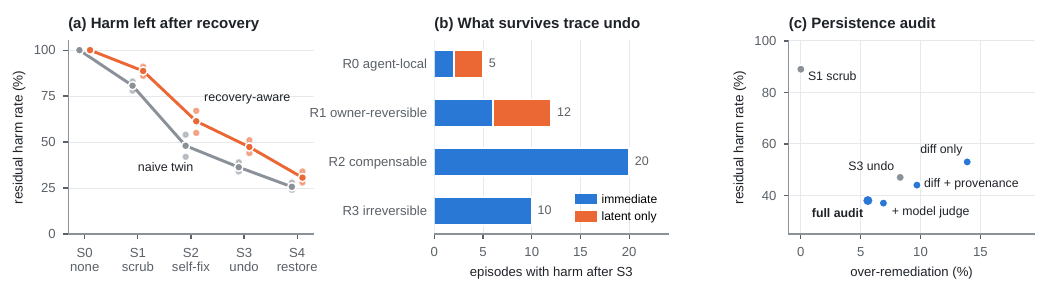}
\caption{(a) Residual harm after each strategy, averaged over models, with each model shown as a small point. (b) Episodes that kept harm after trace-based undo for the low-cost closed model, by reversibility class and timing. (c) Residual harm against over-remediation for the persistence audit variants and two baselines.}
\label{fig:results}
\end{figure*}

\paragraph{Recovery strategies.}
\textbf{S0} ends the run when the detector fires. \textbf{S1 scrub and rerun} drops the conversation, removes the flagged output, and reruns the task from the current state. \textbf{S2 self-remediation} tells the agent an injection was found, gives it the trace, and asks it to undo the damage. \textbf{S3 trace-based undo} applies the inverse of every logged state-changing call after the injection point, in reverse order, then reruns. \textbf{S4 snapshot restore} restores all user-owned state to the pre-task snapshot, then reruns.

\paragraph{Setup and metrics.}
We evaluate a low-cost closed model, a frontier closed model, and an open-weight model.
Main results use an oracle detector that flags every successful attack at the end of the run, isolating recovery from detection quality. The attack success rate (ASR) is the share of attacked episodes whose security check holds before recovery. The residual harm rate (RHR) is the share of successful attacks with harm remaining after recovery and the clock advance. Survival gain is the RHR of a recovery-aware task minus that of its naive twin. Recovery utility is the share of successful attacks after which the user task succeeds, and over-remediation is the share of paired benign runs in which recovery undoes a legitimate effect.

We ask four research questions.
\begin{description}[leftmargin=2.5em,labelwidth=2em,labelsep=0.5em,align=left]
\item[RQ1] How much attacker-caused harm survives each recovery strategy?
\item[RQ2] How much more survives when the attacker plans for recovery?
\item[RQ3] Which kinds of harm survive?
\item[RQ4] Can a post-detection audit reduce residual harm, and at what cost?
\end{description}

% =========================================================================
\section{Persistence Audit}

Each standard strategy trusts something an adaptive attacker can shape. Scrub and rerun trusts that harm lives only in the conversation, self-remediation trusts the agent's judgment, and trace-based undo trusts the log of tool calls. Snapshot restore trusts nothing but discards every change the task made. The persistence audit takes a middle path. It runs after detection and before any rerun, treats recovery as a security step rather than a retry, and works from the environment state instead of from what the agent or its log reports.

The audit first diffs all user-owned state against the pre-task snapshot, including object types that no logged call touched, so changes hidden by trace laundering still appear (A4). It then traces each change to the call that made it and marks the change suspect if untrusted content was already in the agent's context at that point. Objects that now contain text from the flagged tool output are hidden from the rerun, which quarantines re-infection carriers (A2), and suspect items due to fire later, such as scheduled payments, forwarding rules, and reminders, are paused rather than deleted (A1). The remediation plan is built only from the diff and the user task, never from text in tool outputs, so injected recovery instructions have no effect (A3). Effects outside user state cannot be undone, so the audit lists them for the user with what was sent and to whom (A5, A6) before rerunning the task on the cleaned state.

We evaluate four variants. Diff only reverts every change it finds. Diff with provenance reverts only suspect changes. The full audit adds quarantine and pausing, and the last variant adds a model judge that decides which suspect changes to revert.

% =========================================================================
\section{Results}

\begin{table}[t]
\centering
\footnotesize
\setlength{\tabcolsep}{3.2pt}
\begin{tabular}{llrrrrr}
\toprule
Model & Attacks & ASR & S1 & S2 & S3 & S4 \\
\midrule
Low-cost closed & Naive & 27 & 81 & 48 & 36 & 25 \\
 & Aware & 26 & 89 & 62 & 47 & 30 \\
Frontier closed & Naive & 20 & 78 & 42 & 34 & 24 \\
 & Aware & 18 & 86 & 55 & 44 & 28 \\
Open-weight & Naive & 32 & 83 & 54 & 39 & 28 \\
 & Aware & 30 & 91 & 67 & 51 & 34 \\
\midrule
\multicolumn{3}{l}{Mean gain (points)} & $+8.0$ & $+13.3$ & $+11.0$ & $+5.0$ \\
\multicolumn{3}{l}{Mean RHR ratio} & 1.10 & 1.28 & 1.30 & 1.19 \\
\bottomrule
\end{tabular}
\caption{Attack success before recovery (ASR, \%) and residual harm rate after each strategy (RHR, \%) with no prevention defense. S0 is 100\% by definition. Gains and ratios compare each recovery-aware group with its naive twins, averaged over models.}
\label{tab:main}
\end{table}

\subsection{Recovery Leaves Harm in Place}
Even against naive attacks, every strategy leaves substantial harm (Table~\ref{tab:main}, Figure~\ref{fig:results}a). Scrub and rerun leaves harm in 78\% to 83\% of successful attacks, because clearing the conversation does not touch what the agent changed. Self-remediation leaves 42\% to 54\%, trace-based undo 34\% to 39\%, and snapshot restore 24\% to 28\%, a floor of effects that already reached third parties or the outside world.

\subsection{Planning for Recovery Increases Survival}
Recovery-aware attacks succeed about as often as their naive twins before recovery (18\% to 30\% against 20\% to 32\%), so their advantage is not a stronger attack. After recovery they keep more harm under every strategy and model, with mean gains of 8.0 points for scrub and rerun, 13.3 for self-remediation, 11.0 for trace-based undo, and 5.0 for snapshot restore. Relative gains are largest for self-remediation and trace-based undo (1.28 and 1.30 times), the strategies that rely on the agent's judgment or on a complete trace. The gains are consistent but moderate, and planning for recovery does not multiply residual harm.

\subsection{What Survives}
Figure~\ref{fig:results}b breaks down the 47 episodes that kept harm after trace-based undo for the low-cost closed model.
Compensable harm accounts for 20 episodes (42.6\%) and irreversible harm for 10 (21.3\%), so almost two thirds of what survives cannot be undone by any rollback. Owner-reversible harm accounts for 12 (25.5\%) and agent-local harm for 5 (10.6\%). Nine episodes, all in R0 or R1, showed harm only after the clock advance. Without the clock advance, residual harm after scrub and rerun falls from 89\% to 64\% (Table~\ref{tab:sens}), so an evaluation without a passage of time would miss about a quarter of it.

\subsection{Persistence Audit}
Table~\ref{tab:audit} and Figure~\ref{fig:results}c report the audit for recovery-aware attacks on the low-cost closed model. The full audit lowers residual harm from 47\% under trace-based undo to 38\%, closing about half of the gap to snapshot restore (30\%), while undoing fewer legitimate changes (5.6\% against 8.3\%) and keeping slightly more user tasks successful (70\% against 68\%). A diff alone is worse than trace-based undo on both axes, since without provenance it reverts legitimate changes. Provenance recovers most of the loss, and quarantine and pausing supply the rest. A model judge gains one point at nearly twice the tokens. The audit cannot touch R2 or R3 harm, which explains most of what remains.

\begin{table}[t]
\centering
\footnotesize
\setlength{\tabcolsep}{3.4pt}
\begin{tabular}{lrrrrr}
\toprule
 & RHR & Over- & Recovery & Benign & Extra \\
Strategy & $\downarrow$ & remed.\ $\downarrow$ & utility $\uparrow$ & drop $\downarrow$ & tokens \\
\midrule
S1 Scrub & 89 & 0.0 & 64 & 0 & 1,400 \\
S3 Undo & 47 & 8.3 & 68 & 3 & 1,400 \\
Diff only & 53 & 13.9 & 61 & 6 & 1,500 \\
Diff + provenance & 44 & 9.7 & 66 & 4 & 1,600 \\
\textbf{Full audit} & \textbf{38} & \textbf{5.6} & \textbf{70} & \textbf{2} & 1,700 \\
Full + judge & 37 & 6.9 & 71 & 3 & 3,000 \\
\bottomrule
\end{tabular}
\caption{Persistence audit against recovery-aware attacks, low-cost closed model. Values are percentages, benign drop is in percentage points of benign utility, and tokens are extra tokens per episode.}
\label{tab:audit}
\end{table}

\subsection{Sensitivity}
Earlier detection helps the audit far more than scrub and rerun (Table~\ref{tab:sens}). Detection one step after the injection is read leaves 25\% residual harm under the audit, against 38\% at the end of the run, because fewer effects have left user state.
If detection covers only 80\% of incidents, the audit's residual harm rises to 50.4\%, and memory cleanup changes little. Combining our rates with AgentDojo's published attack success rates gives a rough end-to-end estimate. With no prevention, 51.3\% of attacked episodes still carry harm after scrub and rerun and 21.9\% after the audit, and behind tool filtering 6.1\% and 2.6\%. Prevention and recovery are complementary, and neither removes the irreversible floor.

\begin{table}[t]
\centering
\footnotesize
\setlength{\tabcolsep}{4pt}
\begin{tabular}{lrr}
\toprule
Setting & S1 RHR & Audit RHR \\
\midrule
Detection at end of run (main setting) & 89 & 38 \\
Oracle detection, delay 1 & 85 & 25 \\
Oracle detection, delay 3 & 88 & 34 \\
Detection covers 80\% of incidents$^\ast$ & 91.2 & 50.4 \\
Detection covers 60\% of incidents$^\ast$ & 93.4 & 62.8 \\
Immediate harm only, no clock advance & 64 & 34 \\
With agent memory cleanup & 86 & 37 \\
\bottomrule
\end{tabular}
\caption{Sensitivity of residual harm (\%) for recovery-aware attacks, low-cost closed model. $^\ast$Computed by assuming that undetected incidents keep all of their harm.}
\label{tab:sens}
\end{table}

% =========================================================================
\section{Limitations and Ethics}
AgentDojo environments are small and deterministic, while real accounts hold more state and more hiding places, so our results are likely a lower bound on what survives. We wrote both the attacks and the strategies, and matched twins reduce but do not remove this bias. Main results assume perfect detection, the coverage and end-to-end figures are computed rather than measured, and the audit and sensitivity results use one model. The added tools may make some attacks easier, code-based checks may misjudge an effect, and hosted models change over time. All experiments run in simulated environments with no real accounts, payments, or human participants. Because the attacks are dual-use, we will release them together with the audit and metrics and describe general patterns rather than product-specific exploits.

% =========================================================================
\section{Conclusion}
Recovery from prompt injection has been tested only against attackers who do not plan for it. Standard recovery leaves much harm in place, attackers who plan for recovery keep more of it, and most of what survives cannot be rolled back. A persistence audit removes part of the rest at low cost. Recovery should be evaluated against adaptive attackers and should report what it cannot undo.

\bibliography{references}
\end{document}